\documentclass[letterpaper,10pt,journal]{IEEEtran}
\usepackage{amsmath,amssymb}
\usepackage{graphicx}
\usepackage{booktabs,xcolor}
\usepackage[hidelinks]{hyperref}
\hypersetup{
  pdftitle={ANR-RC: Training-Free Video Anomaly Detection with Adaptive Normality References and Residual Calibration},
  pdfauthor={Yuanhong Zhong, Xiang Yan, Huzhi Li, Jun Tian}
}

\newcommand{\emptyglyph}{\mathord{\pdfliteral direct {/Span << /ActualText <FEFF2300> >> BDC}\varnothing\pdfliteral direct {EMC}}}
\makeatletter
\newenvironment{columnplot}{\par\noindent\begin{minipage}{\linewidth}\def\@captype{figure}\centering\setlength{\abovecaptionskip}{3pt}}{\end{minipage}\par}
\makeatother
\begin{document}

\title{ANR-RC: Training-Free Video Anomaly Detection with\\Adaptive Normality References and Residual Calibration}

\author{Yuanhong~Zhong, \IEEEmembership{Senior Member, IEEE}, Xiang~Yan, Huzhi~Li, and Jun~Tian%
\thanks{This work was supported in part by the National Natural Science Foundation of China under Grant 62372074, in part by the General Projects of the Natural Science Foundation of Chongqing under Grant CSTB2023NSCQ-MSX0274, and in part by the Fundamental Research Funds for the Central Universities under Grant 2023CDJKYJH050. (Corresponding author: Yuanhong Zhong.)}%
\thanks{\raggedright The authors are with the School of Microelectronics and Communication Engineering, Chongqing University, Chongqing 401331, China (e-mail: \mbox{zhongyh@cqu.edu.cn}; \mbox{yanxiang75@163.com}; \protect\newline \mbox{1466011251@qq.com}; \mbox{tianjun@stu.cqu.edu.cn}).}}

\maketitle

\begin{abstract}
Video anomaly detection (VAD) aims to localize events that deviate from routine activity in a scene. Training-free detectors often use descriptions of routine activity as a reference for normality. Yet the same description may match normal frames more closely in one video and anomalous frames more closely in another. We propose Adaptive Normality References and Residual Calibration (ANR-RC), a training-free framework that adapts the reference and scoring directions to each video. ANR-RC assigns less weight to normal descriptions that respond more strongly to candidate events than to reference windows in the same video. Reference-conditioned axis projection then discounts directions along which routine activity varies widely relative to the candidate displacement. A signed quadratic term distinguishes windows with similar linear scores by comparing their departures from visually matched references. To retain contrast when an event extends into neighboring windows, ANR-RC combines local context with a video-specific normal reference and restricts the resulting feature residual to the span of the category axes. Positive gains in these projections calibrate the anomaly score. ANR-RC achieves a frame-level area under the receiver operating characteristic curve (AUC) of 91.27\% on UCF-Crime and 94.61\% on XD-Violence, with 82.12\% average precision on the latter.
\end{abstract}


\section{Introduction}

Video anomaly detection (VAD) aids surveillance by localizing incidents such as assaults, thefts, and traffic accidents in untrimmed videos~\cite{ref1}. Localizing an incident requires distinguishing it from routine activity that may involve many of the same actions. In a retail setting, for instance, a shopper and a shoplifter may both take an item from a shelf. Weakly supervised detectors learn this distinction from video-level labels~\cite{ref1},~\cite{ref2}, reducing the cost of temporal annotation while still requiring examples of the events of interest.

Pretrained vision--language models (VLMs)~\cite{ref3},~\cite{ref4} enable training-free VAD by relating visual observations to natural language. LAVAD~\cite{ref5} uses a language model to interpret sequences of frame captions. Embedding-based detectors can represent routine activity directly through normal descriptions. PRISM~\cite{ref6} uses their mean embedding as the origin of its category projections, while NOVA~\cite{ref7} augments the normal reference with a visual anchor. The value of a description as evidence of normality depends on which parts of a video it matches.

\begin{figure}[!t]
  \centering
  \includegraphics[width=\linewidth]{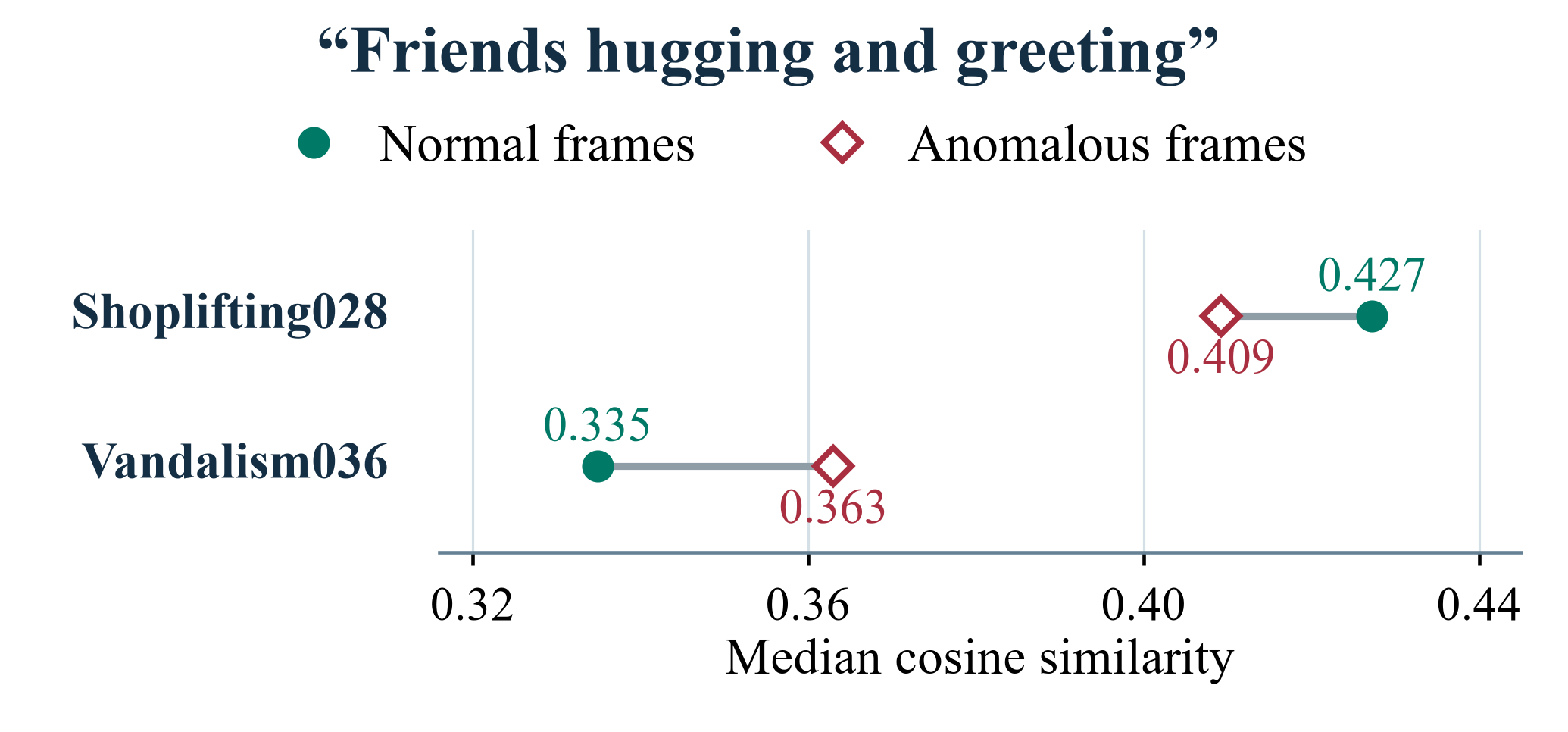}
  \caption{Median cosine similarity to the same description for normal and anomalous frames in two UCF-Crime videos.}
  \label{fig:1}
\end{figure}

Fig.~\ref{fig:1} illustrates this dependence for the description ``Friends hugging and greeting.'' In \mbox{Shoplifting028}, the median similarity is higher for normal frames than for anomalous frames. In \mbox{Vandalism036}, the ordering reverses. Treating a strong match as evidence of normality in the latter video could suppress the response to the event itself.

One way to account for this reversal is to assign the description less weight when estimating the normal center in \mbox{Vandalism036}. On a fixed category axis, however, moving the center shifts the linear responses of all windows by the same amount. If the event differs from its surroundings mainly along directions orthogonal to that axis, the projection still captures little of the difference.

\begin{figure*}[!t]
  \centering
  \includegraphics[width=\linewidth]{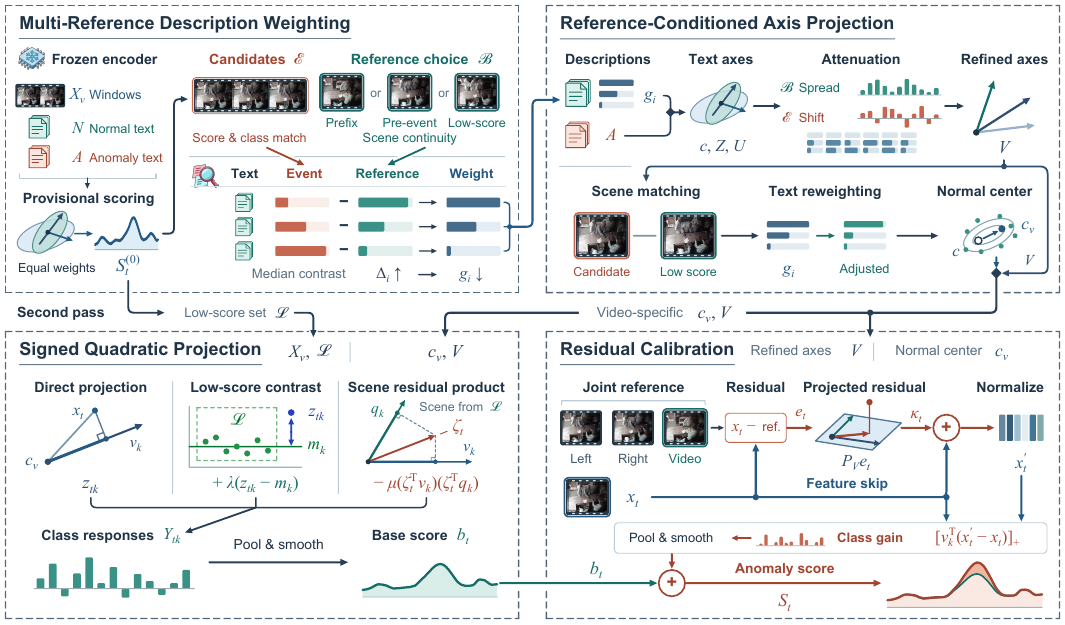}
  \caption{Overview of ANR-RC. The contrast between event candidates $\mathcal{E}$ and reference windows $\mathcal{B}$ determines the description weights $g_i$. The set $\mathcal{L}$ of windows with low provisional scores provides the category baselines and scene references for the second pass. The refined category axes support both signed quadratic projection and residual calibration. Frames are from UCF-Crime. Bars and curves are schematic.}
  \label{fig:2}
  \vspace{-1.64pt}
\end{figure*}

We propose Adaptive Normality References and Residual Calibration (ANR-RC) for training-free VAD (Fig.~\ref{fig:2}). We use each normal description's relative affinity for routine activity and suspected events to adapt both the origin and the directions of projection. Since an event may persist across neighboring windows, we calibrate the resulting scores using both local context and a video-level normal reference.

We make three contributions.\nopagebreak

\begin{itemize}
\item We estimate the relevance of each normal description by contrasting its responses to candidate events and reference windows. The resulting weights determine both the normal center and the dispersion used to construct the category axes.

\item We refine the axes by attenuating directions along which reference variation is large relative to candidate displacements. A signed quadratic term captures interactions between axial and orthogonal displacements that a linear score omits.

\item We calibrate scores with a single feature residual that combines local and video references. The category subspace constrains which contextual changes affect the score.
\end{itemize}

\section{Related Work}

\subsection{Supervision in Video Anomaly Detection}

The supervision available during training determines how a detector can estimate routine activity. Given only normal videos, one-class detectors measure deviations through reconstruction~\cite{ref8} or prediction~\cite{ref9}. Memories of recurring patterns support both tasks~\cite{ref10},~\cite{ref11}. VADMamba~\cite{ref12} models temporal regularity with a state space model, while PA-VAD~\cite{ref13} uses synthetic anomalies to supplement normal videos. When unlabeled training videos also contain anomalies, estimating normality requires identifying reliable examples. Cooperative learning~\cite{ref14}, self-training guided by scene dynamicity~\cite{ref15}, and pseudo-label refinement~\cite{ref16},~\cite{ref17} address this ambiguity.

With video-level labels, the main ambiguity concerns which segments account for a positive label. Multiple-instance ranking~\cite{ref1} compares the highest-scoring segments across videos. Feature magnitude~\cite{ref2}, temporal attention~\cite{ref18}, and alignment with language~\cite{ref19},~\cite{ref20} help identify these segments. A single event may span several segments, and its appearance varies across categories. Category-specific experts~\cite{ref21} model this diversity, while graph reasoning~\cite{ref22} relates connected segments. Other approaches improve discrimination through triplet learning~\cite{ref23}, auxiliary modalities~\cite{ref24}, or comparisons with retrieved normal prototypes~\cite{ref25}.

Even with a frozen VLM, video labels can guide the choice of questions~\cite{ref26} or supervise classifiers on hidden states~\cite{ref27} and selected attention heads~\cite{ref28}.

\subsection{Training-Free Event Localization}

A single frame may reveal an action while leaving its significance unclear. LAVAD~\cite{ref5} interprets sequences of captions, whereas ASK-Hint~\cite{ref29} poses questions about actions and interactions. The duration of the relevant context also varies from one event to another. EventVAD~\cite{ref30} uses event boundaries to group frames, and VADTree~\cite{ref31} represents events at multiple temporal scales. UGHR~\cite{ref32} retrieves additional context when the available visual evidence leaves the prediction uncertain.

Context also affects how a detector assigns evidence to individual frames. DeCoVAD~\cite{ref33} gives attention keys and values different temporal dependencies. FAM-VAD~\cite{ref34} treats the temporal extent of an event as uncertain and sums the probabilities of candidate intervals that contain each frame.

\subsection{References for Anomaly Scoring}

The choice of reference determines what constitutes a departure from routine activity. Flashback~\cite{ref35} retrieves captions of normal and anomalous events. PRISM~\cite{ref6} whitens category contrasts relative to the normal text center using the pooled covariance of all descriptions. NOVA~\cite{ref7} estimates a visual anchor from the first sampled embeddings of a video, while SphereVAD~\cite{ref36} uses cross-video scene information and spherical prototypes to refine segment representations.

VIDE~\cite{ref37} uses low-scoring clips to adjust the normal text center and high-scoring clips to refine anomaly directions. ANR-RC compares each normal description's responses to candidate and reference windows, using the resulting weights to estimate both the center and the dispersion of normal descriptions.

\section{Method}

ANR-RC scores each video in two passes (Fig.~\ref{fig:2}). A frozen vision--language encoder embeds video windows and descriptions of normal and anomalous activity in a shared space. With equal weights on normal descriptions, the first pass yields provisional scores $S_t^{(0)}$. These scores and category similarities identify event candidates, while scene continuity guides the choice of reference windows. For each normal description, the difference in median response between these sets determines its weight in estimating the center and category axes. We refine the axes by comparing candidate displacements with variation among reference windows and adjust the center using scene matches. The second pass uses the updated center $c_v$ and axes $V$ to compute signed quadratic responses, which we pool and smooth to obtain the base score $b_t$. We project each window's deviation from a joint local and video-level reference onto the span of $V$ and use the projected residual to update its feature. The final score $S_t$ combines $b_t$ with the pooled and smoothed positive changes in category projections.

\subsection{From Descriptions to Provisional Scores}

The rows of $X_v\in\mathbb{R}^{T\times d}$ and $N\in\mathbb{R}^{M\times d}$ are the unit embeddings $x_t^\top$ of windows in video $v$ and $n_i^\top$ of normal descriptions, respectively. Column $a_k$ of $A\in\mathbb{R}^{d\times K}$ averages the unit description embeddings for anomaly category $k$.

\emph{Category axes.} A category contrast can be large along directions that also vary widely among normal descriptions. We penalize such directions when estimating the category axes. For weights $g_i>0$, let $\theta_i=g_i/\sum_j g_j$. The weighted center is $c=\sum_i\theta_i n_i$, with direction $n=\operatorname{unit}(c)$. The rows of the centered matrix $Z$ are $\sqrt{\theta_i}(n_i-c)^\top$. We define the axis for category $k$ as
\begin{equation}
  u_k=\operatorname{unit}\bigl[(I+pZ^\top Z)^{-1}D_k\bigr],
  \label{eq:1}
\end{equation}
where $\operatorname{unit}$ denotes normalization to unit length, $I$ is the identity matrix, and $p$ controls the penalty on variation among normal descriptions. Subtracting the same normal center from every category mean can introduce a shared radial component. To limit its influence on category discrimination, we construct $D_k$ by retaining the orthogonal component of $a_k-c$ and a fraction $r$ of its component parallel to $n$,
\begin{equation}
  D_k=(I-(1-r)nn^\top)(a_k-c).
  \label{eq:2}
\end{equation}

The unnormalized axis in (\ref{eq:1}) minimizes $\lVert u-D_k\rVert_2^2+p\lVert Zu\rVert_2^2$ over $u$. The penalty scales with the weighted variance of normal projections onto $u$. The solution scales the component of $D_k$ along each eigendirection of the weighted covariance $Z^\top Z$ by $1/(1+p\nu)$, where $\nu$ is the corresponding eigenvalue.

\emph{Provisional scoring.} With $g_i=1$ and $r=1$, (\ref{eq:1})--(\ref{eq:2}) yield a center $c^{(0)}$ and axes $U^{(0)}$ shared by all videos with the same descriptions. The first pass projects each window onto these axes,
\begin{equation}
  z_{tk}^{(0)}=(x_t-c^{(0)})^\top u_k^{(0)}.
  \label{eq:3}
\end{equation}

Both passes aggregate a response matrix $Y$ by pooling across categories and smoothing over time,
\begin{equation}
  \mathcal{R}_\tau(Y)_t=G_\sigma\left[\sum_k\pi_{tk}Y_{tk}\right],
  \label{eq:4}
\end{equation}
where $\pi_{t:}=\operatorname{softmax}(Y_{t:}/\tau)$ gives the category weights at temperature $\tau$ for that pass and $G_\sigma$ is a Gaussian filter with standard deviation $\sigma$. In the first pass, we use $S_t^{(0)}=\mathcal{R}_\tau(z^{(0)})_t$ to select windows.

\subsection{Multi-Reference Description Weighting}

\emph{Event candidates.} We require a high provisional score $S_t^{(0)}$ and a strong match to an anomaly category, quantified by $M_t^\star=\max_k x_t^\top\operatorname{unit}(a_k)$. For each signal, we estimate a threshold from the median and scaled median absolute deviation of its prefix. We retain runs in which both signals exceed their thresholds for a minimum duration. Within these runs, we rank windows by the sum of their excesses above the thresholds, each divided by the corresponding robust scale. Temporal nonmaximum suppression yields a set of peaks $\mathcal{E}$. If the runs jointly exceed the coverage limit, we set $\mathcal{E}=\emptyglyph$ (Section~IV-A).

\emph{Normal references.} A change of scene can make the prefix a poor reference for a later event. We estimate scene continuity by the median cosine similarity of window pairs at a prescribed temporal lag. When continuity meets the threshold, the reference set $\mathcal{B}$ consists of prefix windows. At lower continuity, we select low-scoring windows preceding the earliest qualifying run, leaving a temporal gap before its onset. If the interval is too short, we use low-scoring windows from the full video. With no candidates, we set $\mathcal{B}=\emptyglyph$.

\emph{Response contrast.} For nonempty $\mathcal{E}$, we compare the median responses of each normal description $i$ to the peaks and the references,
\begin{equation}
  \Delta_i=\operatorname{med}_{t\in\mathcal{E}}x_t^\top n_i-\operatorname{med}_{t\in\mathcal{B}}x_t^\top n_i.
  \label{eq:5}
\end{equation}

Positive contrasts indicate a closer match to the candidates. We sort the contrasts in descending order and denote the adjacent values at ranks $j=\lceil\phi M\rceil$ and $j+1$ by $a_\phi$ and $b_\phi$, where $\phi$ is the upper-tail fraction. For $a_\phi>0$, the weight of description $i$ is
\begin{equation}
  g_i=f+(1-f)\operatorname{sigmoid}^{2}\!\left(\frac{[(a_\phi+b_\phi)/2]_+-\Delta_i}{\max(\beta(a_\phi-b_\phi),\epsilon)}\right).
  \label{eq:6}
\end{equation}

Here $[s]_+=\max(s,0)$, $f$ is the weight floor, and $\beta$ scales the transition width with the gap $a_\phi-b_\phi$, subject to a minimum of $\epsilon$. We use uniform weights when $\mathcal{E}$ is empty or $a_\phi\leq 0$. Squaring the sigmoid further attenuates weights near the transition point. Even the description with the largest contrast retains a weight of at least $f$. We recompute $c$ and use (\ref{eq:1})--(\ref{eq:2}) to obtain the text axes $U=[u_1,\ldots,u_K]$.

\subsection{Reference-Conditioned Axis Projection}

A direction stable across descriptions can still vary widely across reference windows. We assess whether candidate displacements stand out against this variation in an orthonormal basis $Q$ with first column $n$ and remaining columns given by the right singular vectors of $Z(I-nn^\top)$ whose squared singular values exceed a numerical cutoff. Let $q_j^\star$ be column $j$ of $Q$ and $C=Q^\top U$ the coefficients of the text axes in this basis.

We match each candidate to references by visual similarity. Let $X_{\mathcal{E}}$ and $X_{\mathcal{B}}$ collect the corresponding rows of $X_v$. The candidate displacements in $Q$ are
\begin{equation}
  H=\left[X_{\mathcal{E}}-\operatorname{softmax}\!\left(\frac{X_{\mathcal{E}}X_{\mathcal{B}}^\top}{\tau_m}\right)X_{\mathcal{B}}\right]Q,
  \label{eq:7}
\end{equation}
where the softmax operates across reference windows at temperature $\tau_m$. For direction $j$, let $s_j$ be the population standard deviation of $X_{\mathcal{B}}q_j^\star$ and $a_j^\star$ the mean absolute value of $H_{:j}$. We normalize the signed mean displacement as $d_j=\operatorname{mean}(H_{:j})/\max(s_j+a_j^\star,\epsilon)$. The attenuation factor for category $k$ is
\begin{equation}
  R_{jk}=\frac{s_j}{s_j+a_j^\star+\epsilon}\bigl(1-[d_j\operatorname{sign}(C_{jk})]_+\bigr).
  \label{eq:8}
\end{equation}

The first factor measures reference spread relative to candidate displacement. The second limits attenuation when displacements consistently favor category $k$. We set the first (radial) row of $R$ to zero and refine the axes as
\begin{equation}
  V=\operatorname{colnorm}\bigl(U-Q(R\odot C)\bigr),
  \label{eq:9}
\end{equation}
where $\odot$ denotes elementwise multiplication and $\operatorname{colnorm}$ normalizes each column to give $V=[v_1,\ldots,v_K]$. Before normalization, the coefficient of $q_j^\star$ becomes $(1-R_{jk})C_{jk}$. The component outside the span of $Q$ is preserved. In the absence of candidates, $V=U$.

\emph{Scene-matched center.} To reduce the influence of category evidence on scene matching, we compare windows after projecting their embeddings onto the orthogonal complement of the span of $V$. Let $s_{tu}$ be the cosine similarity between these projections. For each candidate $t$, we rank visually similar, temporally separated windows $u$ with low first-pass scores by $s_{tu}/\tau_s-\log(1+\lvert t-u\rvert/d_c)$. Here $\tau_s$ and $d_c$ set the similarity and time scales. A softmax over the top affinities weights the original embeddings of the matches.

Let $\xi_{ti}$ denote the projection of the difference between candidate $t$ and its matched mean onto $n_i$. Across matched candidates, we multiply the median of $\xi_{ti}$ by the absolute mean of its signs to obtain $\delta_i^\star$. Consistently positive displacements reduce the contribution of description $i$ to the center. We form the weighted mean $\tilde{c}$ using $g_i(1-\tanh([\delta_i^\star]_+/s_c))$, where $s_c$ sets the contrast scale. To retain only differences in how the update shifts category projections, we remove their common offset. With $\bar{v}$ denoting the mean column of $V$, we set
\begin{equation}
  c_v=\tilde{c}-\bigl((\tilde{c}-c)^\top\bar{v}\bigr)(V^\dagger)^\top\mathbf{1},
  \label{eq:10}
\end{equation}
where $V^\dagger$ is the pseudoinverse and $\mathbf{1}$ is a vector of $K$ ones. When all $K$ singular directions are retained, (\ref{eq:10}) centers the shifts in $V^\top(\tilde{c}-c)$ by subtracting their mean. With no eligible matches, $c_v=c$.

\subsection{Signed Quadratic Projection}

For each window $t$ and category $k$, the second pass computes $z_{tk}=(x_t-c_v)^\top v_k$. To account for categories that score highly throughout a scene, we form a set $\mathcal{L}$ of the $\max(1,\lfloor T/3\rfloor)$ windows with the lowest $S_t^{(0)}$. Their median second-pass projection $m_k=\operatorname{med}_{u\in\mathcal{L}}z_{uk}$ provides a category baseline. Their weighted mean embedding provides a scene reference for each $t$.

\emph{Scene displacement.} Using the scene similarities $s_{tu}$ from Section~III-C, we assign each $u\in\mathcal{L}$ a weight
\begin{equation}
  w_{tu}\propto\frac{\exp(s_{tu}/\tau_s)}{1+\lvert t-u\rvert/d_s},\qquad\sum_{u\in\mathcal{L}}w_{tu}=1.
  \label{eq:11}
\end{equation}

We use the same scene temperature $\tau_s$ as in the center update, with a separate temporal scale $d_s$. We compute $\zeta_t=x_t-\sum_{u\in\mathcal{L}}w_{tu}x_u$ for every window. The sum includes $t$ itself when $t\in\mathcal{L}$.

\emph{Projection directions.} Let $d_k^\star=\operatorname{unit}(a_k-c_v)$ denote the category contrast after the center update. Its component orthogonal to $v_k$ does not contribute to the linear response. Two windows with the same axial displacement can differ along this omitted direction. To distinguish them, we define
\begin{equation}
  h_k=(I-v_k v_k^\top)d_k^\star,\qquad q_k=h_k+\lVert h_k\rVert_2^2 v_k.
  \label{eq:12}
\end{equation}

The squared length of $h_k$ is the squared sine of the angle between $d_k^\star$ and $v_k$. As the two directions align, both components of $q_k$ vanish. The product of the scene projections onto these two directions corrects the median-adjusted response,
\begin{equation}
  Y_{tk}=z_{tk}+\lambda(z_{tk}-m_k)-\mu(\zeta_t^\top v_k)(\zeta_t^\top q_k).
  \label{eq:13}
\end{equation}

For $\mu>0$, the signed correction raises the response when the two scene projections have opposite signs and lowers it when they agree. Writing $u=\zeta_t^\top v_k$, the product expands to $u(\zeta_t^\top h_k)+\lVert h_k\rVert_2^2 u^2$. The first term couples axial and orthogonal displacements. The second penalizes axial displacement in proportion to the squared sine of the angle between the axis and the category contrast.

\emph{Base score.} Applying (\ref{eq:4}) to the second-pass responses in (\ref{eq:13}) gives $b_t=\mathcal{R}_\tau(Y)_t$. We calibrate this score using changes in the linear category projections.

\subsection{Residual Calibration}

A short event can stand out against the windows on either side. When an event persists, however, both neighborhoods may resemble the current window. We therefore compare each window with a joint reference that combines its local context with the normal activity estimated for the video.

\emph{Joint reference.} Let $L_t$ and $R_t$ be the unit-normalized means of the left and right neighborhoods of window $t$. Let $r_v$ be the unit-normalized mean of the visual features in $\mathcal{B}$, using the low-scoring set $\mathcal{L}$ when $\mathcal{B}$ is empty. The residual relative to their joint reference is
\begin{equation}
  e_t=x_t-\frac{L_t+R_t+r_v}{3}.
  \label{eq:14}
\end{equation}

When $L_t=R_t=x_t$, the displacement reduces to $(x_t-r_v)/3$. A sustained event can thus retain a response even when the local contrast vanishes.

\emph{Feature update.} Agreement between the two neighborhoods favors a larger update. A strong match to a normal description relative to the video-specific center $c_v$ reduces its magnitude. We set the step size to
\begin{equation}
  \kappa_t=\left[L_t^\top R_t-\max\nolimits_i x_t^\top(n_i-c_v)\right]_+.
  \label{eq:15}
\end{equation}

Let $P_V$ denote the orthogonal projector onto the span of the refined category axes. We add the projected displacement to the original feature and normalize the result,
\begin{equation}
  x_t^{\prime}=\operatorname{unit}(x_t+\kappa_t P_V e_t).
  \label{eq:16}
\end{equation}

Since $V^\top P_V=V^\top$, the full and projected residuals give identical category responses before normalization. Components outside the category subspace can still change the norm of the updated feature and thus rescale every category response. Projecting the residual in (\ref{eq:16}) removes this source of variation.

\emph{Class gain.} For each category, we retain the positive part of the change in its linear projection, $\delta_{tk}=[v_k^\top(x_t^{\prime}-x_t)]_+$. We pool these increments using the updated feature and the matching temperature $\tau_m$ from (\ref{eq:7}),
\begin{equation}
  a_t^+=\operatorname{softmax}(V^\top x_t^{\prime}/\tau_m)^\top\delta_t,
  \label{eq:17}
\end{equation}
where $\delta_t$ collects the $K$ increments. Let $I_t$ indicate that both neighborhoods contain at least one window. We set the gain to zero elsewhere and smooth the gain sequence with a Gaussian kernel of standard deviation $\sigma_a$. The final anomaly score is
\begin{equation}
  S_t=b_t+I_t[G_{\sigma_a}\ast(I\odot a^+)]_t.
  \label{eq:18}
\end{equation}

\section{Experiments}

\subsection{Experimental Setup}

\emph{Datasets and metrics.} We evaluate ANR-RC on all 290 test videos of UCF-Crime (UCF)~\cite{ref1} and all 800 test videos of XD-Violence (XD)~\cite{ref38}. We report the frame-level area under the receiver operating characteristic curve (AUC) on both datasets and average precision (AP) on XD. Each score covers 16 frames from the window onset. We extend the last score to the end of the video and pool frames across the test set. We use the same hyperparameter configuration for both datasets.

\begin{table}[!t]
  \caption{Reported performance on UCF-Crime and XD-Violence (\%)}
  \label{tab:comparison}
  \centering
  \small
  \setlength{\tabcolsep}{2pt}
  \renewcommand{\arraystretch}{1.22}
  \newcommand{\methodgroup}[1]{%
    \multicolumn{4}{@{}l@{}}{%
      \setlength{\fboxsep}{0pt}%
      \rlap{\colorbox[HTML]{EDF2F5}{\makebox[\columnwidth][l]{%
        \strut\hspace{.35em}\textbf{\textit{#1}}}}}}}
  \begin{tabular*}{\columnwidth}{@{\extracolsep{\fill}}lccc@{}}
    \toprule
    \makebox[.46\columnwidth][l]{\textbf{Method}} & \textbf{UCF AUC} & \textbf{XD AUC} & \textbf{XD AP} \\
    \midrule
    \methodgroup{One-class} \\
    VADMamba (pred.)~\cite{ref12}            & 72.23 &    -- &    -- \\
    PA-VAD (real + synth.)~\cite{ref13}      & 82.50 & 95.10 &    -- \\
    \methodgroup{Weakly supervised} \\
    Sultani et al. (C3D)~\cite{ref1}         & 75.41 &    -- &    -- \\
    VERA~\cite{ref26}                        & 86.55 & 88.26 & 70.54 \\
    HiProbe-VAD~\cite{ref27}                 & 86.72 &    -- & 82.15 \\
    HeadHunt-VAD~\cite{ref28}                & 87.03 &    -- & 82.63 \\
    CLIP-TSA~\cite{ref18}                    & 87.58 &    -- & 82.19 \\
    VadCLIP~\cite{ref19}                     & 88.02 &    -- & 84.51 \\
    DSANet~\cite{ref20}                      & 89.44 &    -- & 86.95 \\
    TLMA~\cite{ref23}                        & 89.47 & 95.63 & 86.78 \\
    $\pi$-VAD (I3D)~\cite{ref24}             & 90.33 &    -- & 85.37 \\
    LAS-VAD (I3D)~\cite{ref22}               & 91.05 &    -- & 89.96 \\
    GS-MoE~\cite{ref21}                      & 91.58 & 94.52 & 82.89 \\
    Hu et al. (audio + video)~\cite{ref25}   &    -- &    -- & 85.71 \\
    \methodgroup{Unsupervised} \\
    C2FPL~\cite{ref16}                       & 80.65 & 80.09 &    -- \\
    CLAP (centralized)~\cite{ref17}          & 80.90 & 81.71 &    -- \\
    DyAnNet~\cite{ref15}                     & 84.50 &    -- &    -- \\
    \methodgroup{Training-free} \\
    LAVAD~\cite{ref5}                        & 80.28 & 85.36 & 62.01 \\
    EventVAD~\cite{ref30}                    & 82.03 & 87.51 & 64.04 \\
    UGHR~\cite{ref32}                        & 82.84 & 91.81 & 77.19 \\
    VADTree (visual)~\cite{ref31}            & 84.74 & 90.44 & 67.82 \\
    PRISM (PE)~\cite{ref6}                   & 85.85 & 94.09 & 80.31 \\
    SphereVAD (offline)~\cite{ref36}         & 86.38 & 95.74 & 86.99 \\
    FAM-VAD~\cite{ref34}                     & 86.85 & 92.20 & 76.59 \\
    Flashback (PE)~\cite{ref35}              & 87.29 & 90.54 & 75.13 \\
    VIDE (PE)~\cite{ref37}                   & 88.25 & 95.09 & 85.29 \\
    DeCoVAD~\cite{ref33}                     & 88.30 & 91.59 & 75.64 \\
    PRISM (Qwen)~\cite{ref6}                 & 88.85 & 93.42 & 77.48 \\
    VIDE (Qwen)~\cite{ref37}                 & 89.67 & 93.83 & 81.50 \\
    ASK-Hint~\cite{ref29}                    & 89.83 & 90.31 &    -- \\
    NOVA~\cite{ref7}                         & 89.86 & 95.07 & 84.82 \\
    VIDE (PE + Qwen)~\cite{ref37}            & 90.32 & 95.94 & 86.84 \\
    \textbf{ANR-RC (ours)}            & \textbf{91.27} & 94.61 & 82.12 \\
    \bottomrule
  \end{tabular*}
\end{table}

\emph{Feature extraction.} Following PRISM~\cite{ref6}, we sample one frame every 16 frames and advance a seven-frame window by one sampled frame. For videos with fewer than seven samples, we repeat the last sample to fill one window. Qwen3-VL-Embedding-2B~\cite{ref4} encodes windows and descriptions.

\emph{Projection and pooling.} For (\ref{eq:1})--(\ref{eq:4}), we set $(p,r,\tau)=(15,1,1)$ in the first pass and $(3,0.15,0.25)$ in the second, where $p$ penalizes text dispersion, $r$ controls radial retention, and $\tau$ is the pooling temperature. We set $\sigma=12$ windows in both passes.

\emph{Candidates and references.} Over the first $\min(6,T)$ windows, we set each threshold to the median plus a multiple of the median absolute deviation scaled by 1.4826. The multipliers are 1.5 for the provisional score and 0.5 for category similarity. Runs must last at least 3 windows and cover at most 75\% of the video in total. We retain up to $\lceil 0.05T\rceil$ peaks with a suppression radius of 6 windows.

We assess scene continuity at lag $\min(16,T-1)$ with a threshold of 0.85. We use up to 7 prefix windows in continuous scenes. Otherwise, we exclude the 8 windows immediately before the first run and select the 7 lowest-scoring earlier windows. If fewer than 7 remain, we select the lowest-scoring 5\% of the video, bounded to 5--32 windows and capped at $T$.

\emph{Description weighting and axis refinement.} We set $\phi=0.05$, $f=0.002$, and $\beta=0.50$ in the weighting rule (\ref{eq:5})--(\ref{eq:6}). We set $\tau_m=0.035$ in (\ref{eq:7}) and use $\epsilon=10^{-6}$ in (\ref{eq:6}) and (\ref{eq:8}) and a cutoff of $10^{-7}$ for squared singular values. For (\ref{eq:10}), we search the lowest-scoring $\min(T,\max(3,\lfloor T/3\rfloor))$ windows and retain up to 5 matches per candidate with similarity at least 0.78 and separation of at least 7 windows. We set $d_c=28$ windows and $s_c=0.01$.

\begingroup\interlinepenalty=10000 \emph{Signed quadratic projection.} The center update and (\ref{eq:11}) share the scene temperature $\tau_s=0.10$. We set $d_s=7$ windows. The median contrast and quadratic term in (\ref{eq:13}) have coefficients $\lambda=0.30$ and $\mu=15$, respectively.\par\endgroup

\emph{Residual calibration.} On each side of the current window, we average up to four window features at offsets of 7--10 windows. We reuse $\tau_m=0.035$ in (\ref{eq:17}) and set $\sigma_a=4$ windows in (\ref{eq:18}).

\setlength{\floatsep}{9pt plus 1pt minus 1pt}
\setlength{\textfloatsep}{11pt plus 1pt minus 1pt}
\newlength{\usualparskip}\setlength{\usualparskip}{\parskip}
\setlength{\parskip}{0pt plus 5pt}
\subsection{Comparison With Existing Methods}

Table~\ref{tab:comparison} groups published results by supervision. PE denotes Perception Encoder. NOVA averages over five description sets, and offline SphereVAD uses information across videos. Dashes denote unavailable or differently defined metrics.

ANR-RC achieves 91.27\% AUC on UCF, the highest training-free result in Table~\ref{tab:comparison}. On XD, dual-encoder VIDE~\cite{ref37} leads this group in AUC. With Qwen alone, ANR-RC achieves 94.61\% AUC and 82.12\% AP, 0.78 and 0.62 percentage points above the corresponding VIDE results.

\subsection{Comparison With PRISM and Component Ablations}

\emph{Matched baseline.} We run PRISM~\cite{ref6} on the same embeddings with the frame assignment in Section~IV-A, a ridge coefficient of 0.01, a pooling temperature of 0.25 and a Gaussian smoothing scale of 12 windows.

\begin{table}[!t]
  \caption{Reproduced baseline and module ablations (\%)}
  \label{tab:ablation}
  \centering
  \small
  \setlength{\tabcolsep}{2pt}
  \renewcommand{\arraystretch}{1.055}
  \begin{tabular*}{\columnwidth}{@{\extracolsep{\fill}}lccc@{}}
    \toprule
    \makebox[.46\columnwidth][l]{\textbf{Configuration}} & \textbf{UCF AUC} & \textbf{XD AUC} & \textbf{XD AP} \\
    \midrule
    Baseline (PRISM, reproduced)     & 88.52 & 93.59 & 77.90 \\
    No description adaptation        & 90.43 & 94.43 & 81.45 \\
    Weighted covariance whitening    & 90.36 & 94.14 & 81.29 \\
    No residual calibration          & 90.60 & 94.17 & 80.02 \\
    \textbf{ANR-RC (full)}            & 91.27 & 94.61 & 82.12 \\
    \bottomrule
  \end{tabular*}
\end{table}

ANR-RC improves UCF AUC, XD AUC and XD AP over PRISM by 2.75, 1.02 and 4.22 percentage points (Table~\ref{tab:ablation}). The respective 95\% confidence intervals from 5,000 paired bootstrap resamples of videos are [1.35, 4.41], [0.55, 1.55] and [2.36, 6.03] points.

\begin{table}[!t]
  \caption{Estimated processing speed on an NVIDIA GeForce RTX 4090 with shared streaming feature extraction}
  \label{tab:speed}
  \centering
  \small
  \renewcommand{\arraystretch}{1.055}
  \begin{tabular*}{0.84\columnwidth}{@{\extracolsep{\fill}}lc@{}}
    \toprule
    \textbf{Method} & \textbf{Throughput (FPS)} \\
    \midrule
    PRISM~\cite{ref6} & 9.63 \\
    ANR-RC (ours) & 9.63 \\
    \bottomrule
  \end{tabular*}
\end{table}

\emph{Processing speed.} Feature extraction largely determines the processing speed of both ANR-RC and PRISM (Table~\ref{tab:speed}).

\emph{Normal reference.} With reference conditioning in (\ref{eq:9}) retained, replacing uniform weights with response weighting and scene-matched center adaptation improves UCF AUC by 0.84 points and XD AP by 0.67 points.

\emph{Category axes.} We replace only the second-pass axis estimator in (\ref{eq:1})--(\ref{eq:2}) and (\ref{eq:7})--(\ref{eq:9}) with PRISM whitening~\cite{ref6}. Normal descriptions receive the weights in (\ref{eq:6}) in both the normal mean and pooled covariance. Anomaly descriptions enter the covariance with unit weights. With the same center update, scoring rule and calibration, ANR-RC gains 0.91 points in UCF AUC, 0.47 in XD AUC and 0.83 in XD AP over weighted whitening.

\begin{table}[!t]
  \caption{Quadratic projection and residual calibration (\%)}
  \label{tab:calibration}
  \centering
  \small
  \setlength{\tabcolsep}{2pt}
  \renewcommand{\arraystretch}{1.055}
  \begin{tabular*}{\columnwidth}{@{\extracolsep{\fill}}lccc@{}}
    \toprule
    \makebox[.46\columnwidth][l]{\textbf{Configuration}} & \textbf{UCF AUC} & \textbf{XD AUC} & \textbf{XD AP} \\
    \midrule
    No quadratic term                & 90.86 & 94.26 & 80.48 \\
    Neighborhoods only in (\ref{eq:14})       & 90.98 & 94.39 & 80.84 \\
    Video reference only in (\ref{eq:14})     & 91.01 & 94.10 & 81.17 \\
    Unprojected residual             & 90.96 & 94.31 & 80.51 \\
    \textbf{ANR-RC (full)}            & 91.27 & 94.61 & 82.12 \\
    \bottomrule
  \end{tabular*}
\end{table}

\emph{Quadratic response.} The signed product in (\ref{eq:13}) couples axial and orthogonal displacements. It improves AUC on both datasets and raises XD AP by 1.64 points (Table~\ref{tab:calibration}).

\emph{Residual calibration.} Calibration improves UCF AUC, XD AUC and XD AP by 0.67, 0.44 and 2.10 points (Table~\ref{tab:ablation}). Combining the two references in (\ref{eq:14}) yields higher AUC on both datasets than either alone. On XD, the joint reference yields 82.12\% AP compared with 80.84\% for neighborhoods and 81.17\% for the video reference. Omitting the subspace projection in (\ref{eq:16}) reduces AP to 80.51\%.

\begin{table}[!t]
  \caption{Normal center and category axis ablations (\%)}
  \label{tab:geometry}
  \centering
  \small
  \setlength{\tabcolsep}{2pt}
  \renewcommand{\arraystretch}{1.04}
  \begin{tabular*}{\columnwidth}{@{\extracolsep{\fill}}lccc@{}}
    \toprule
    \makebox[.46\columnwidth][l]{\textbf{Configuration}} & \textbf{UCF AUC} & \textbf{XD AUC} & \textbf{XD AP} \\
    \midrule
    PRISM (reproduced) & 88.52 & 93.59 & 77.90 \\
    Static linear projection & 88.85 & 93.93 & 78.69 \\
    \midrule
    \multicolumn{4}{@{}l}{\emph{Base score $b_t$}} \\
    Neither & 89.17 & 94.11 & 79.82 \\
    Center only & 89.30 & 94.21 & 80.18 \\
    Axes only & 90.32 & 93.98 & 79.33 \\
    Center and axes & 90.60 & 94.17 & 80.02 \\
    \midrule
    \multicolumn{4}{@{}l}{\emph{Calibrated score $S_t$}} \\
    Neither & 90.03 & 94.48 & 81.71 \\
    Center only & 90.26 & 94.64 & 82.25 \\
    Axes only & 90.99 & 94.40 & 81.34 \\
    Center and axes & 91.27 & 94.61 & 82.12 \\
    \midrule
    \multicolumn{4}{@{}l}{\emph{Axis ablations with $c_v$ fixed (calibrated)}} \\
    Unweighted mean in (\ref{eq:2}) & 90.90 & 94.61 & 82.11 \\
    Unweighted scatter in (\ref{eq:1}) & 91.19 & 94.61 & 82.07 \\
    No attenuation in (\ref{eq:9}) & 90.88 & 94.64 & 82.30 \\
    \bottomrule
  \end{tabular*}
\end{table}

\emph{Center and axis updates.} The static baseline in Table~\ref{tab:geometry} pools and smooths linear projections from (\ref{eq:1})--(\ref{eq:2}) with equal weights and second-pass parameters. We compute $(c_v,V)$ once per video and substitute the center, axes or both for their static counterparts. All four pairs use the same candidates, references and smoothing scales.

After calibration, joint adaptation improves UCF AUC, XD AUC and XD AP over the fixed pair by 1.24, 0.13 and 0.41 points. Among these four pairs, the center alone gives the highest XD AUC and AP. With $c_v$ fixed, updating the axes raises UCF AUC from 90.26\% to 91.27\%.

\emph{Axis construction.} The last three rows of Table~\ref{tab:geometry} each modify one step of the full axis estimator while holding $c_v$ fixed. Using equal description weights to compute $c$ and $n$ in (\ref{eq:2}) lowers UCF AUC by 0.37 points, compared with 0.08 points when equal weights are used only for $Z^\top Z$ in (\ref{eq:1}). Omitting reference conditioning in (\ref{eq:9}) lowers UCF AUC by 0.39 points but raises XD AP by 0.18 points.

\setlength{\parskip}{\usualparskip}
\subsection{Parameter Sensitivity}

Figs.~\ref{fig:3}--\ref{fig:6} show changes in percentage points relative to the default configuration. We vary one parameter at a time over 11 equally spaced values. Vertical dashed lines mark the defaults.

\vspace{3pt}
\begin{columnplot}
\includegraphics[width=\linewidth]{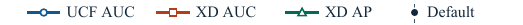}\par
\includegraphics[width=\linewidth]{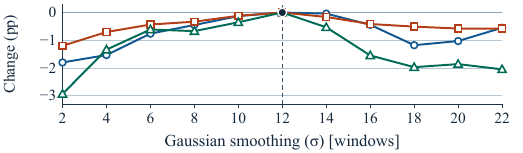}
\caption{Gaussian smoothing in (\ref{eq:4}), $\sigma=12$ windows.}
  \label{fig:3}
\end{columnplot}
\vspace{4pt}
\begin{columnplot}
\includegraphics[width=\linewidth]{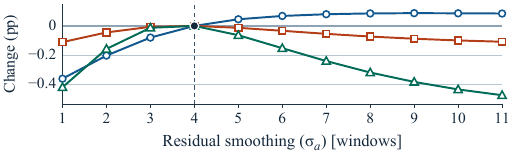}
\caption{Residual smoothing in (\ref{eq:18}), $\sigma_a=4$ windows.}
  \label{fig:4}
\end{columnplot}
\vspace{3pt}

\emph{Temporal smoothing.} The first Gaussian kernel smooths the provisional scores used for candidate selection and the base scores computed with the updated axes. All three metrics peak at $\sigma=12$ windows (Fig.~\ref{fig:3}). The second kernel smooths only the residual gain. Both XD metrics peak at $\sigma_a=4$ windows, while UCF AUC rises slightly before leveling off (Fig.~\ref{fig:4}).

\vspace{3pt}
\begin{columnplot}
\includegraphics[width=\linewidth]{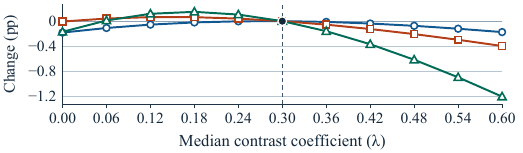}
\caption{Median contrast coefficient in (\ref{eq:13}), $\lambda=0.30$.}
  \label{fig:5}
\end{columnplot}
\vspace{4pt}
\begin{columnplot}
\includegraphics[width=\linewidth]{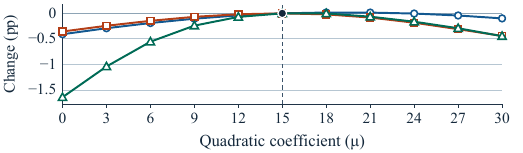}
\caption{Quadratic coefficient in (\ref{eq:13}), $\mu=15$.}
  \label{fig:6}
\end{columnplot}
\vspace{3pt}

\emph{Projection coefficients.} The median contrast in (\ref{eq:13}) measures how far a response exceeds its low-score reference. UCF AUC peaks at $\lambda=0.30$, whereas XD AUC and AP peak at smaller values (Fig.~\ref{fig:5}). Adding the quadratic term with $\mu=15$ improves all three metrics over $\mu=0$. Doubling this coefficient to 30 brings XD AUC below the value obtained without the quadratic term (Fig.~\ref{fig:6}).

\subsection{Qualitative Results}

In the selected examples (Figs.~\ref{fig:7}--\ref{fig:10}), ANR-RC scores annotated intervals higher and surrounding activity lower on average than PRISM (Table~\ref{tab:ablation}). All plots share a score scale. Dots mark ANR-RC scores for the frames shown.

\vspace{3pt}
\begin{columnplot}
\setlength{\abovecaptionskip}{2pt}
\includegraphics[width=\linewidth]{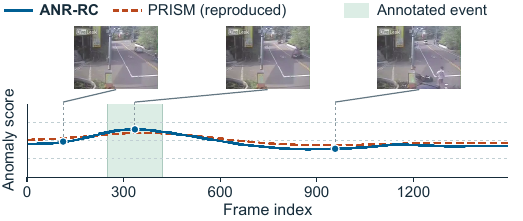}
\caption{RoadAccidents124 on UCF-Crime.}
\label{fig:7}
\end{columnplot}
\par\smallskip
\begin{columnplot}
\setlength{\abovecaptionskip}{2pt}
\includegraphics[width=\linewidth]{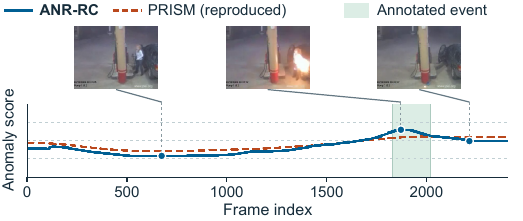}
\caption{Explosion029 on UCF-Crime.}
\label{fig:8}
\end{columnplot}
\par\smallskip

In RoadAccidents124 (Fig.~\ref{fig:7}), both scores peak near the collision, but the ANR-RC score falls further afterward. In Explosion029 (Fig.~\ref{fig:8}), both scores rise before the explosion. The ANR-RC score peaks as flames appear and declines as they subside.

\vspace{3pt}
\begin{columnplot}
\setlength{\abovecaptionskip}{2pt}
\includegraphics[width=\linewidth]{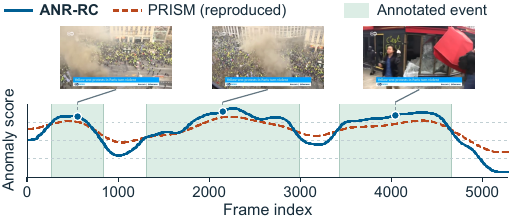}
\caption{Protest coverage on XD-Violence.}
\label{fig:9}
\end{columnplot}
\par\smallskip
\begin{columnplot}
\setlength{\abovecaptionskip}{2pt}
\includegraphics[width=\linewidth]{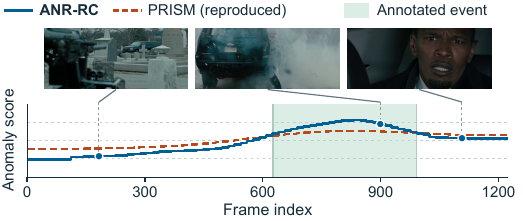}
\caption{\emph{Law Abiding Citizen} (2009) on XD-Violence.}
\label{fig:10}
\end{columnplot}
\par\smallskip

In the news report (Fig.~\ref{fig:9}), the ANR-RC score drops more sharply on each return to the studio, separating the three protest intervals more clearly. In \emph{Law Abiding Citizen} (Fig.~\ref{fig:10}), the curves cross near the onset of the attack. ANR-RC scores the preceding scene lower and the attack itself higher.

\section{Conclusion}

A description of routine activity can match an anomalous event more closely than its surroundings. ANR-RC uses this contrast to adapt both the normal reference and the category axes to each video. Joint adaptation improves frame-level AUC on UCF-Crime and XD-Violence and AP on XD-Violence over fixed centers and axes. The relative contributions differ across datasets. Updating the axes accounts for most of the gain on UCF-Crime, whereas updating the center alone gives the best results on XD-Violence among the four configurations. Projecting the feature residual onto the category subspace improves all three metrics over using the unrestricted residual.


\begin{thebibliography}{99}
\interlinepenalty=10000


\setlength{\baselineskip}{8.8pt}
\setlength{\itemsep}{0pt plus .25pt minus .35pt}
\bibitem{ref1} W. Sultani, C. Chen, and M. Shah, ``Real-world anomaly detection in surveillance videos,'' in \emph{Proc. IEEE Conf. Comput. Vis. Pattern Recognit. (CVPR)}, 2018, pp. 6479--6488.

\bibitem{ref2} Y. Tian, G. Pang, Y. Chen, R. Singh, J. W. Verjans, and G. Carneiro, ``Weakly-supervised video anomaly detection with robust temporal feature magnitude learning,'' in \emph{Proc. IEEE/CVF Int. Conf. Comput. Vis. (ICCV)}, 2021, pp. 4975--4986.

\bibitem{ref3} A. Radford \emph{et al.}, ``Learning transferable visual models from natural language supervision,'' in \emph{Proc. Int. Conf. Mach. Learn. (ICML)}, 2021, vol. 139, pp. 8748--8763.

\bibitem{ref4} M. Li \emph{et al.}, ``Qwen3-VL-Embedding and Qwen3-VL-Reranker: A unified framework for state-of-the-art multimodal retrieval and ranking,'' \emph{arXiv:2601.04720}, 2026.

\bibitem{ref5} L. Zanella, W. Menapace, M. Mancini, Y. Wang, and E. Ricci, ``Harnessing large language models for training-free video anomaly detection,'' in \emph{Proc. IEEE/CVF Conf. Comput. Vis. Pattern Recognit. (CVPR)}, 2024, pp. 18527--18536.

\bibitem{ref6} Y. Chen, Z. Ding, and Y. Shang, ``PRISM: Training-free video anomaly detection via intrinsic statistical modeling,'' in \emph{Proc. Int. Conf. Mach. Learn. (ICML)}, 2026, vol. 306, pp. 14037--14049.

\bibitem{ref7} W.-C. Yin, Y.-C. Kao, C.-K. Lin, and Y.-C. Tseng, ``NOVA: Normal-side modeling for training-free zero-shot video anomaly detection,'' \emph{arXiv:2609.06360}, 2026.

\bibitem{ref8} M. Hasan, J. Choi, J. Neumann, A. K. Roy-Chowdhury, and L. S. Davis, ``Learning temporal regularity in video sequences,'' in \emph{Proc. IEEE Conf. Comput. Vis. Pattern Recognit. (CVPR)}, 2016, pp. 733--742.

\bibitem{ref9} W. Liu, W. Luo, D. Lian, and S. Gao, ``Future frame prediction for anomaly detection: A new baseline,'' in \emph{Proc. IEEE Conf. Comput. Vis. Pattern Recognit. (CVPR)}, 2018, pp. 6536--6545.

\bibitem{ref10} D. Gong \emph{et al.}, ``Memorizing normality to detect anomaly: Memory-augmented deep autoencoder for unsupervised anomaly detection,'' in \emph{Proc. IEEE/CVF Int. Conf. Comput. Vis. (ICCV)}, 2019, pp. 1705--1714.

\bibitem{ref11} H. Park, J. Noh, and B. Ham, ``Learning memory-guided normality for anomaly detection,'' in \emph{Proc. IEEE/CVF Conf. Comput. Vis. Pattern Recognit. (CVPR)}, 2020, pp. 14372--14381.

\bibitem{ref12} E. González-Amorós, A. Chueco, M. Máximo, C. Viegas, A. Peidró, and L. Paya, ``Testing video anomaly detection through state space models on challenging real-world surveillance datasets,'' in \emph{Proc. Int. Conf. Informatics Control Autom. Robot. (ICINCO)}, 2026, vol. 1, pp. 639--648, doi: 10.\allowbreak{}5220/\allowbreak{}0015459500004979.

\bibitem{ref13} S. Hashimoto, Y. Wang, H. Nishimura, and M. Kurokawa, ``PA-VAD: Diffusion-based pseudo-only video anomaly detection via domain-aligned memory updates,'' in \emph{Proc. Eur. Conf. Comput. Vis. (ECCV)}, 2026, pp. 173--190, doi: 10.\allowbreak{}1007/\allowbreak{}978-3-032-37419-6\_10.

\bibitem{ref14} M. Z. Zaheer, A. Mahmood, M. H. Khan, M. Segu, F. Yu, and S.-I. Lee, ``Generative cooperative learning for unsupervised video anomaly detection,'' in \emph{Proc. IEEE/CVF Conf. Comput. Vis. Pattern Recognit. (CVPR)}, 2022, pp. 14744--14754.

\bibitem{ref15} K. V. Thakare, Y. Raghuwanshi, D. P. Dogra, H. Choi, and I.-J. Kim, ``DyAnNet: A scene dynamicity guided self-trained video anomaly detection network,'' in \emph{Proc. IEEE/CVF Winter Conf. Appl. Comput. Vis. (WACV)}, 2023, pp. 5541--5550.

\bibitem{ref16} A. Al-lahham, N. Tastan, M. Z. Zaheer, and K. Nandakumar, ``A coarse-to-fine pseudo-labeling (C2FPL) framework for unsupervised video anomaly detection,'' in \emph{Proc. IEEE/CVF Winter Conf. Appl. Comput. Vis. (WACV)}, 2024, pp. 6793--6802.

\bibitem{ref17} A. Al-lahham, M. Z. Zaheer, N. Tastan, and K. Nandakumar, ``Collaborative learning of anomalies with privacy (CLAP) for unsupervised video anomaly detection: A new baseline,'' in \emph{Proc. IEEE/CVF Conf. Comput. Vis. Pattern Recognit. (CVPR)}, 2024, pp. 12416--12425.

\bibitem{ref18} H. K. Joo, K. Vo, K. Yamazaki, and N. Le, ``CLIP-TSA: CLIP-assisted temporal self-attention for weakly-supervised video anomaly detection,'' in \emph{Proc. IEEE Int. Conf. Image Process. (ICIP)}, 2023, pp. 3230--3234, doi: 10.\allowbreak{}1109/\allowbreak{}ICIP49359.\allowbreak{}2023.\allowbreak{}10222289.

\bibitem{ref19} P. Wu \emph{et al.}, ``VadCLIP: Adapting vision-language models for weakly supervised video anomaly detection,'' in \emph{Proc. AAAI Conf. Artif. Intell. (AAAI)}, 2024, vol. 38, no. 6, pp. 6074--6082, doi: 10.\allowbreak{}1609/\allowbreak{}aaai.\allowbreak{}v38i6.\allowbreak{}28423.

\bibitem{ref20} W. Yin \emph{et al.}, ``Learning to tell apart: Weakly supervised video anomaly detection via disentangled semantic alignment,'' in \emph{Proc. AAAI Conf. Artif. Intell. (AAAI)}, 2026, vol. 40, no. 14, pp. 12027--12035, doi: 10.\allowbreak{}1609/\allowbreak{}aaai.\allowbreak{}v40i14.\allowbreak{}38191.

\bibitem{ref21} G. D'Amicantonio \emph{et al.}, ``Mixture of experts guided by Gaussian splatters matters: A new approach to weakly-supervised video anomaly detection,'' in \emph{Proc. IEEE/CVF Int. Conf. Comput. Vis. (ICCV)}, 2025, pp. 10275--10285, doi: 10.\allowbreak{}1109/\allowbreak{}ICCV51701.\allowbreak{}2025.\allowbreak{}00957.

\bibitem{ref22} Y. Wang and S. Zhao, ``Weakly supervised video anomaly detection with anomaly-connected components and intention reasoning,'' in \emph{Proc. IEEE/CVF Conf. Comput. Vis. Pattern Recognit. (CVPR)}, 2026, pp. 28545--28556.

\bibitem{ref23} R. Xu, R. Wang, Y. Zhang, T. Tao, X. Li, and L. Jing, ``TLMA: Mitigating the impact of weakly labeled information for video anomaly detection,'' in \emph{Proc. IEEE/CVF Conf. Comput. Vis. Pattern Recognit. (CVPR)}, 2026, pp. 35597--35606.

\bibitem{ref24} S. Majhi \emph{et al.}, ``Just dance with $\pi$! A poly-modal inductor for weakly-supervised video anomaly detection,'' in \emph{Proc. IEEE/CVF Conf. Comput. Vis. Pattern Recognit. (CVPR)}, 2025, pp. 24265--24274, doi: 10.\allowbreak{}1109/\allowbreak{}CVPR52734.\allowbreak{}2025.\allowbreak{}02260.

\bibitem{ref25} H. Hu, Y. Liao, T. Tohti, C. Zhao, D. Han, and Z. Zuo, ``Audio-visual fusion and normality knowledge retrieval for weakly supervised video violence detection,'' \emph{Comput. Vis. Image Underst.}, vol. 273, Art. no. 104977, 2026, doi: 10.\allowbreak{}1016/\allowbreak{}j.\allowbreak{}cviu.\allowbreak{}2026.\allowbreak{}104977.

\bibitem{ref26} M. Ye, W. Liu, and P. He, ``VERA: Explainable video anomaly detection via verbalized learning of vision-language models,'' in \emph{Proc. IEEE/CVF Conf. Comput. Vis. Pattern Recognit. (CVPR)}, 2025, pp. 8679--8688, doi: 10.\allowbreak{}1109/\allowbreak{}CVPR52734.\allowbreak{}2025.\allowbreak{}00811.

\bibitem{ref27} Z. Cai, F. Li, Z. Zheng, and Y. Qin, ``HiProbe-VAD: Video anomaly detection via hidden states probing in tuning-free multimodal LLMs,'' in \emph{Proc. ACM Int. Conf. Multimedia (ACM MM)}, 2025, pp. 592--601, doi: 10.\allowbreak{}1145/\allowbreak{}3746027.\allowbreak{}3755575.

\bibitem{ref28} Z. Cai, F. Li, Z. Zheng, H. Bi, and L. He, ``HeadHunt-VAD: Hunting robust anomaly-sensitive heads in MLLM for tuning-free video anomaly detection,'' in \emph{Proc. AAAI Conf. Artif. Intell. (AAAI)}, 2026, vol. 40, no. 24, pp. 19835--19843, doi: 10.\allowbreak{}1609/\allowbreak{}aaai.\allowbreak{}v40i24.\allowbreak{}39066.

\bibitem{ref29} S. Zou, X. Tian, L. Wesemann, F. Waschkowski, Z. Yang, and J. Zhang, ``Unlocking vision-language models for video anomaly detection via fine-grained prompting,'' in \emph{Proc. IEEE/CVF Winter Conf. Appl. Comput. Vis. (WACV)}, 2026, pp. 4223--4233, doi: 10.\allowbreak{}1109/\allowbreak{}WACV61042.\allowbreak{}2026.\allowbreak{}00411.

\bibitem{ref30} Y. Shao \emph{et al.}, ``EventVAD: Training-free event-aware video anomaly detection,'' in \emph{Proc. ACM Int. Conf. Multimedia (ACM MM)}, 2025, pp. 2586--2595, doi: 10.\allowbreak{}1145/\allowbreak{}3746027.\allowbreak{}3754500.

\bibitem{ref31} W. Li, Y. Xu, Y. Rao, Z. Wang, and S. Deng, ``VADTree: Explainable training-free video anomaly detection via hierarchical granularity-aware tree,'' in \emph{Adv. Neural Inf. Process. Syst.}, vol. 38, 2025, pp. 164634--164666, doi: 10.\allowbreak{}52202/\allowbreak{}085713-4959.

\bibitem{ref32} J. Zheng \emph{et al.}, ``Training-free video anomaly detection via uncertainty-guided hierarchical retrieval with vision-language models,'' \emph{IEEE Trans. Multimedia}, vol. 28, pp. 16390--16404, 2026, doi: 10.\allowbreak{}1109/\allowbreak{}TMM.\allowbreak{}2026.\allowbreak{}3733016.

\bibitem{ref33} I. Song and J. Lee, ``Seeing together, reasoning apart: Decoupled key-value construction for training-free video anomaly detection,'' \emph{arXiv:2612.09472}, 2026.

\bibitem{ref34} I. Song and J. Lee, ``Marginalizing temporal answers for training-free video anomaly detection,'' \emph{arXiv:2612.09485}, 2026.

\bibitem{ref35} H. Lee, H. Kim, I.-J. Kim, and Y. Choi, ``Flashback: Memory-driven zero-shot, real-time video anomaly detection,'' \emph{arXiv:2505.15205}, 2025.

\bibitem{ref36} C. Huang \emph{et al.}, ``SphereVAD: Training-free video anomaly detection via geodesic inference on the unit hypersphere,'' \emph{arXiv:2605.08003}v1, 2026.

\bibitem{ref37} K. D. Nguetche, A. Belal, L. Hollard, E. Granger, and M. Pedersoli, ``VIDE: Training-free video anomaly detection via visual intrinsic distribution estimation,'' \emph{arXiv:2611.32138}, 2026.

\bibitem{ref38} P. Wu \emph{et al.}, ``Not only look, but also listen: Learning multimodal violence detection under weak supervision,'' in \emph{Proc. Eur. Conf. Comput. Vis. (ECCV)}, 2020, pp. 322--339, doi: 10.\allowbreak{}1007/\allowbreak{}978-3-030-58577-8\_20.

\end{thebibliography}
\end{document}